\documentclass[11pt,a4paper]{article}
\usepackage[margin=2.4cm]{geometry}
\usepackage[T1]{fontenc}
\usepackage[utf8]{inputenc}
\usepackage{lmodern}
\usepackage{microtype}
\usepackage{amsmath,amssymb}
\usepackage{booktabs}
\usepackage{array}
\usepackage{graphicx}
\usepackage{caption}
\usepackage{tikz}
\usetikzlibrary{arrows.meta,positioning,shapes.geometric}
\usepackage[round,authoryear]{natbib}
\usepackage{xcolor}
\usepackage{url}
\usepackage[colorlinks=true,linkcolor=blue!50!black,citecolor=blue!50!black,urlcolor=blue!50!black]{hyperref}

\hypersetup{pdftitle={Uncertainty-Aware Risk Control for AI Agents},pdfauthor={Michail Spitieris, Massimiliano Ruocco, Per Gunnar Auran}}
\graphicspath{{./}}
\newcommand{\eps}{\varepsilon}
\newcommand{\Rhat}{\widehat{R}}
\newcommand{\code}[1]{\texttt{#1}}

\title{\textbf{Uncertainty-Aware Risk Control for AI Agents}}
\author{Michail Spitieris\textsuperscript{1} \qquad Massimiliano Ruocco\textsuperscript{1,2} \qquad Per Gunnar Auran\textsuperscript{1}\\[4pt]
\normalsize\textsuperscript{1}SINTEF Digital, Norway \qquad \textsuperscript{2}NTNU, Norway\\[2pt]
\small\texttt{\{michail.spitieris, massimiliano.ruocco, per.gunnar.auran\}@sintef.no}}
\date{}

\begin{document}
\maketitle

\begin{abstract}
In multi-step AI agents, errors introduced at an early stage can propagate through subsequent decisions and lead to an incorrect final answer, even when the remaining steps are locally correct. We introduce \code{ucagent}, a framework for controlling final-answer error in multi-step language-model agents. At each step, the controller weighs the expected reduction in final-answer error against the cost of resampling, backtracking or requesting review. We evaluate each policy on the trajectories it generates, counting errors that persist after intervention. For a fixed pipeline and independent calibration tasks drawn from the deployment distribution, Learn-then-Test bounds the probability of selecting a policy whose population error exceeds a specified target. Across three short reasoning benchmarks with simulated expert review, a calibrated threshold was competitive with the full controller when one reliable reviewer was available. On MuSiQue, the threshold policy cost 57\% less than random review at a nominal 10\% target. Observed error rates were 8.5\% and 7.0\%, respectively. How well an uncertainty score ranked step errors did not by itself predict the cost of the resulting policy.
\end{abstract}

\section{Introduction}\label{sec:intro}
In a multi-step agentic workflow, a language model can retrieve evidence, use it to choose an action, and pass the result to the next step \citep{yao2023react}. Later decisions depend on what the agent retrieved and which intermediate answers it accepted. An agent can therefore reason correctly from a mistaken intermediate answer and still reach a wrong final answer, as errors propagate across the steps of compositional tasks \citep{dziri2023faith}. This raises a practical question about human oversight: where in the workflow can an expert still catch a mistake and change the outcome?

Agent frameworks can pause a workflow for human input \citep{langgraph,wu2023autogen}. Deciding when to intervene requires answers to three questions.
\begin{enumerate}\setlength{\itemsep}{0pt}
\item \textbf{Uncertainty estimation.} How likely is the current step to be wrong?
\item \textbf{Intervention selection.} Which available action offers enough expected reduction in final-answer error to justify its cost?
\item \textbf{Risk control.} Which policy settings pass a statistical test against the operator's target for final-answer error?
\end{enumerate}

We introduce \code{ucagent}, an open framework that addresses all three questions. Step-level estimates guide individual actions. A separate calibration procedure uses final answers from complete runs to select a policy. Inaccurate estimates of intervention effects can increase costs or leave no policy selected. The calibration procedure in Section~\ref{sec:ltt} can still bound the probability of selecting a policy above the risk target.

Two features of sequential decisions matter for evaluation. A correction can change subsequent prompts, so a policy's cost and error depend on the trajectories it generates. An intervention can also leave a mistake uncorrected. We therefore count every incorrect final answer, including those that persist after review.

Consider an engineering consultancy in which a soil assessment informs both foundation design and cost estimation. Checking the soil assumption early may prevent errors in both tasks. A final review may detect the same problem only after both teams have completed their work. The choice of when to intervene thus affects both the expected cost and the risk of an incorrect outcome.

\paragraph{Contributions.}
\begin{enumerate}\setlength{\itemsep}{2pt}
\item \textbf{Formulation.} We formulate policy selection as the minimisation of expected cost per task subject to an upper bound on the final-answer error rate.
\item \textbf{Framework.} We combine a value-of-intervention rule with end-to-end policy calibration. We identify when the rule reduces to a fixed threshold and extend it to model consultation and imperfect review.
\item \textbf{Evidence.} We compare policies on three reasoning benchmarks. We examine how the choice of uncertainty score, the range of available interventions and reviewer reliability affect the cost and error of the selected policies.
\end{enumerate}

\section{Related work}\label{sec:related}
\paragraph{Selective prediction and deferral.}
Chow's reject rule assigns a cost to withholding a prediction \citep{chow1970optimum}. Selective classification bounds the error rate among accepted predictions \citep{geifman2017selective}. Learning to defer accounts for the expert's own errors \citep{madras2018predict,mozannar2020consistent}. In sequential settings, transferring control can change subsequent states and costs \citep{joshi2023sequential,balazadeh2022switch}. Model cascades and routers decide whether a cheaper model suffices for each query \citep{chen2023frugalgpt,ong2025routellm}. The two-model rule that defers when the expected gain in accuracy exceeds the cost \citep{jitkrittum2023cascade} is a one-step special case of Section~\ref{sec:controllers}.

\paragraph{Uncertainty in agents.}
Signals of error include agreement among sampled answers \citep{wang2023selfconsistency}, semantic entropy \citep{kuhn2023semantic,farquhar2024semantic} and self-reported confidence \citep{kadavath2022know,lin2022teaching,tian2023just,xiong2024can}. SAUP aggregates uncertainty over a trajectory \citep{zhao2024saup}, while UProp accounts for uncertainty inherited from earlier decisions \citep{duan2025uprop}. We study how the choice of score affects the cost and error of the resulting intervention policy.

\paragraph{Deciding when to intervene.}
ReDAct uses token-level uncertainty to allocate a budget of calls to a larger model \citep{piatrashyn2026redact}. \citet{zhang2026calibration} use counterfactual outcomes to estimate intervention value and show why a calibrated failure score can omit information relevant to that decision. \citet{dong2026voi} compare the expected benefit of clarifying questions with their cost. Reinforcement learning agents can also learn when to request a human reset \citep{xie2022ask}.

\paragraph{Statistical control of help-seeking.}
KnowNo bounds task failure in multi-step planning when human assistance is correct \citep{ren2023knowno}. \citet{kiyani2026strategic} control the risk of acting alone when assistance would have helped. \citet{opoku2026toolchain} aggregate step risks over trajectories and assign zero loss to trajectories with an intervention. \citet{li2026babr} certify selective risk and minimum automation coverage for multi-stage routing. Our target covers all tasks, including those where an intervention changes subsequent prompts or fails to correct an error. Resampling can replace a correct answer with an incorrect one. We therefore use fixed-sequence Learn-then-Test, which accommodates nonmonotone risk across settings \citep{angelopoulos2021ltt,angelopoulos2024crc}.

\section{The \texorpdfstring{\code{ucagent}}{ucagent} framework}\label{sec:framework}
A task consists of a question and a chain of $n$ steps. The answer committed at step $i$ becomes part of the context for subsequent steps. \emph{Local correctness} refers to the subquestion in the context the agent reached. \emph{Final correctness} refers to the original question. They need not coincide: in a two-hop question, the second step can correctly name the birthplace of the person identified by the first step, yet the final answer is wrong if the first step identified the wrong person.

A policy $\pi$ can proceed with the current answer, resample under the same prompt, backtrack to an earlier step and recompute its successors, request a local check, consult a second model or hand over the entire question. A handover ends the run. Let $C_\pi$ be the total cost of model calls and interventions, including the initial samples, and let $Y_\pi$ indicate an incorrect final answer under the task's scoring rule. For a given task distribution and risk target $\alpha$, the objective is
\[
      \min_{\pi}\ \mathbb{E}[C_\pi]
      \qquad\text{subject to}\qquad R(\pi)=\Pr(Y_\pi=1)\leq\alpha .
\]
The expectation includes both task and pipeline randomness. For each controller we search a prespecified one-parameter family of policies. The procedure in Section~\ref{sec:ltt} does not guarantee that the selected policy is the cheapest one satisfying the constraint.

\begin{figure}[!htbp]
\centering
\begin{tikzpicture}[x=1cm,y=1cm, font=\small,
 box/.style={draw=black!63,rounded corners=2pt,align=center,minimum height=.90cm,text width=2.35cm},
 arrow/.style={-{Stealth[length=2mm]},draw=black!75,thick}]
\node[box] (step) at (0,0) {Agent step\\draw samples};
\node[box] (score) at (3.25,0) {Estimate\\step error};
\node[box] (decide) at (6.5,0) {Choose an\\intervention};
\node[box,text width=2.75cm] (act) at (9.95,0) {Proceed, correct\\or hand over};
\draw[arrow] (step)--(score);\draw[arrow] (score)--(decide);\draw[arrow] (decide)--(act);
\draw[arrow] (act.south) -- ++(0,-.48) -| (step.south);
\node[fill=white,font=\footnotesize] at (5.0,-.97) {continue from the updated history if the case remains open};
\node[draw=black!35,rounded corners=2pt,fill=black!4,align=left,text width=12.5cm,minimum height=.85cm] at (5.07,-2.05)
{\textbf{Training.} Estimate step errors and action effects on training tasks.\\
\textbf{Calibration.} Select a policy using final errors on separate tasks.};
\end{tikzpicture}
\caption{A decision within one task (top) and the two stages that precede deployment (bottom). A correction can change the prompts and costs of later steps.}
\label{fig:loop}
\end{figure}
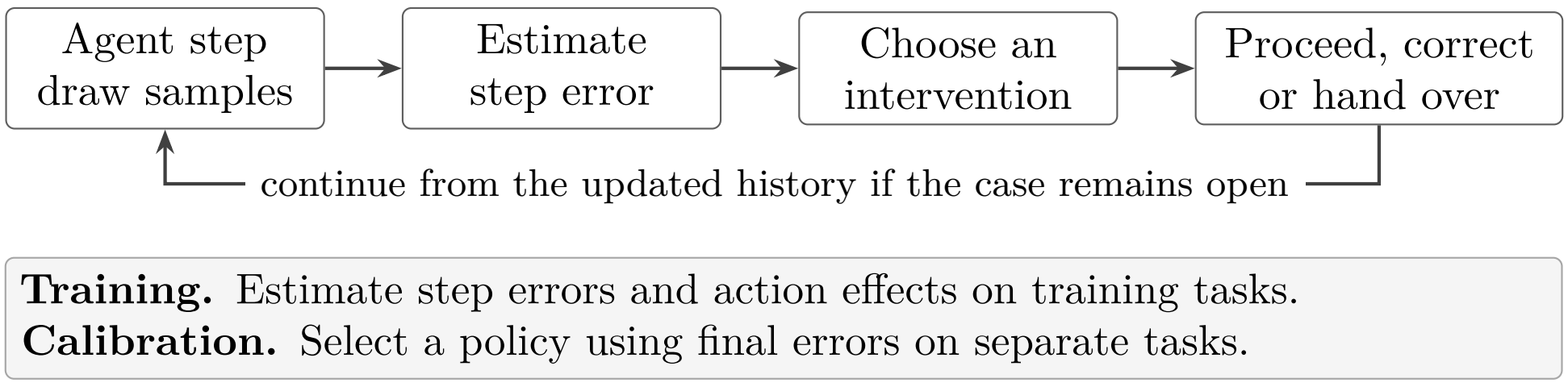

Training and calibration serve different purposes (Figure~\ref{fig:loop}). We estimate step errors and action effects on training tasks. At each step the controller uses these estimates to compare feasible actions. On separate calibration tasks we evaluate the entire pipeline, including the task adapter, reviewer and scoring rule. If a supervisor can override a proposed action, the calibration procedure must account for that behaviour.

\paragraph{Availability of step-level reference answers.}
After an upstream error changes a subquestion, the benchmark generally provides no reference answer for that context. We omit those steps from the local fit. The exact simulated reviewer returns the reference answer when available and retains the proposed answer otherwise. Both outcomes incur the same charge. A full handover returns the reference final answer. All tasks contribute to the final error rate.

\subsection{Step-level error estimation}\label{sec:components}
The model produces $K$ answers to the same prompt. A task-specific equivalence rule groups them into clusters. The agent proposes an answer from the largest cluster, breaking ties in favour of the cluster with the earliest sample. Let $p_j$ be the fraction of draws in cluster $j$, $C_{\max}$ the winning cluster and $c_s$ the confidence stated by draw $s$. We consider four uncertainty scores.
\begin{align*}
u_{\text{disagreement}} &= 1-\max_j p_j ,
&u_{\text{entropy}} &= -\sum_j p_j\log p_j\,/\,\log K ,\\
u_{\text{verbalised}} &= 1-\overline c ,
&u_{\text{weighted}} &= 1-K^{-1}\!\sum_{s\in C_{\max}}c_s .
\end{align*}
We compute normalised semantic entropy from cluster frequencies using task-specific equivalence \citep{kuhn2023semantic,farquhar2024semantic}. Verbalised confidence uses the mean $\overline c$ over all draws that report a confidence \citep{lin2022teaching,tian2023just}. It defaults to disagreement if none do. Our confidence-weighted score modifies Avg-Conf \citep{xiong2024can} by dividing the winning cluster's total confidence by $K$. This preserves differences between unanimous batches. Missing confidence values count as one in this score.

On labelled training steps, isotonic regression fits a nondecreasing map from $u_i$ to the observed step error indicator \citep{zadrozny2002transforming}. We fit separate maps for the initial and expanded batch sizes. The controller uses the estimated error probability $\eps_i$ even in contexts without a reference answer, where we cannot assess its accuracy.

\subsection{Intervention selection}\label{sec:controllers}
Let $w_i$ denote the influence of step $i$ on the final answer. We model the probability that earlier steps have introduced no consequential error as $S_{i-1}=\prod_{j<i}(1-w_j\eps_j)$. We estimate the corresponding factor $G_i$ for later steps by averaging the product over training trajectories without intervention. Unlabelled future steps contribute a factor of one. The projected risk of proceeding is $\Rhat_i(\mathrm{proceed})=1-S_{i-1}(1-w_i\eps_i)G_i$. Correlated errors and later recovery can invalidate this product approximation.

For each feasible action $a$, the controller estimates the reduction in final risk $\Delta_a=\Rhat_i(\mathrm{proceed})-\Rhat_i(a)$ and the additional cost $c_a$. Given a price parameter $\tau$, it applies the rule
\[
        a_i\in\arg\max_{a\ \mathrm{feasible}}\{\Delta_a-\tau c_a\} ,
\]
and proceeds when no intervention has positive net value. This one-step application of the value-of-information criterion \citep{howard1966information} is a heuristic. For resampling, an isotonic fit on nested training samples predicts the error after expanding a batch. Backtracking applies this estimate to the earlier step with the largest $w_j\eps_j$ when eligible and uses mean training errors for the recomputed steps. The projected risk of a full handover is zero under the simulation.

\paragraph{One rule, three configurations.}
Suppose the only alternative to proceeding is an exact local check at price $c_h$. Its projected benefit is $\Delta_h=S_{i-1}G_iw_i\eps_i$. For $S_{i-1}G_i>0$, the controller requests a check when
\[
        w_i\eps_i>\frac{\tau c_h}{S_{i-1}G_i} .
\]
If $c_h/(S_{i-1}G_i)$ is constant across decisions, this condition reduces to $w_i\eps_i>\theta$ for a fixed threshold $\theta$. We call this policy the \emph{calibrated gate}. When the ratio varies, the threshold depends on the state. With additional interventions the same rule compares their net values.

The constant-ratio condition is sufficient for the reduction within the projected risk model. A single reviewer alone does not imply that it holds. We calibrate the gate's threshold $\theta$ and the full controller's price parameter $\tau$ separately and compare them empirically.

\paragraph{A second reviewer.}
The controller can send the current prompt to a larger model. On 213 FinQA training steps, we estimate how often it corrects, repeats or introduces an error, separately for unanimous and non-unanimous batches. We smooth the outcome frequencies with a Dirichlet prior of weight $1/2$ per outcome. Using Bayes' rule, the controller updates the error probabilities after agreement or disagreement, retains the answer with lower estimated error and considers an expert check. The value of consultation includes the expected benefit and cost of that possible check.

\paragraph{An imperfect reviewer.}
Suppose a reviewer misses a wrong answer with probability $m$ and preserves correct answers. The expected reduction from review is $S_{i-1}G_iw_i(1-m)\eps_i$. If the reviewer accepts the proposed answer, the updated probability of error is $me/(me+1-e)$, where the implementation caps the prior at $e=\min(\eps_i,0.99)$. The controller reapplies the same decision rule to determine whether to request a second check.

\subsection{Policy calibration for final-answer error}\label{sec:ltt}
Before observing calibration tasks, fix the model, prompts, sampling procedure, estimator, fitted maps, action prices, reviewer behaviour, scoring rule, controller and ordered grid of settings. At setting $k$, execute the full pipeline $\pi_k$ on $n_c$ calibration tasks and count the final errors $X_k$. For the null $R(\pi_k)>\alpha$, Learn-then-Test uses the one-sided binomial $p$-value $p_k=\Pr\{\mathrm{Bin}(n_c,\alpha)\le X_k\}$ \citep{angelopoulos2021ltt}. Starting with the most conservative setting, continue while $p_k\le\delta$. Stop at the first failure and return the last passing setting $\hat k$, or no selection if the first setting fails.

For independent calibration tasks drawn from the deployment distribution, with the specified pipeline randomness and terminal labels, the fixed-sequence test gives
\[
  \Pr_{\mathrm{cal}}\!\left\{\hat k=\varnothing\ \text{or}\ R(\pi_{\hat k})\le\alpha\right\}\ge 1-\delta .
\]
The probability is over calibration samples. The chance of returning a policy whose population error exceeds $\alpha$ is at most $\delta$. This is a marginal guarantee over tasks. It does not bound risk conditional on selection, guarantee correctness for individual answers or subgroups, or cover distribution shift. Neither step errors nor projected risks are certified. Selecting the cheapest among separately calibrated estimator--controller pairs would require an additional simultaneous selection procedure.

We use \emph{selected} to mean that a setting passed calibration and \emph{nominal target} to mean the value of $\alpha$ used in that test. Observed test error can exceed $\alpha$ through sampling variation. The dependence and protocol revisions described in Section~\ref{sec:limits} further limit the interpretation of these benchmark results.

\section{Experimental design}\label{sec:design}
\paragraph{Tasks and labels.}
We use two-hop MuSiQue questions \citep{trivedi2022musique} with one supporting passage and three distractors per step. Answers match by normalised whole-word containment in either direction. For 2WikiMultiHopQA \citep{ho2020constructing}, we use two-hop compositional and inference chains, exclude relations unsuitable for a single answer and allow word-set and date variants. We report two main splits and a narrower keyword-filtered split. FinQA tasks \citep{chen2021finqa} require two to four arithmetic operations on financial reports. Scoring accounts for numeric tolerance, rounding and percentage notation.

\begin{table}[!htbp]
\centering\small
\begin{tabular}{@{}p{.22\linewidth}p{.70\linewidth}@{}}
\toprule
Setting & Main benchmark protocol\\
\midrule
Generator & \code{gpt-oss:20b} via Ollama, low reasoning effort, temperature 0.7. Five samples per step, expandable to ten.\\
Larger model & \code{gpt-oss:120b} via Ollama, low reasoning effort, temperature 0. One answer per consultation on FinQA.\\
Data & 600 training questions for step errors and action effects. Each evaluation split contains 200 calibration and 200 test questions. One random seed for the main experiment.\\
Prices & A model call costs 0.01 units, a local check 1 and a full handover 10. Resampling incurs the cost of extra calls. Backtracking adds 0.5 to the cost of recomputation. A consultation costs 0.05, with sensitivity analyses at 0.01 and 0.20.\\
Simulated review & Exact local checks where labels are available in Sections~\ref{sec:act1} and~\ref{sec:act2}. Section~\ref{sec:act3} examines missed errors. Full handover returns the reference final answer.\\
Selection & Fixed-sequence Learn-then-Test with $\delta=0.1$. We select settings on calibration questions and evaluate them on held-out test questions.\\
\bottomrule
\end{tabular}
\caption{Experimental settings. Costs include the initial model calls for every policy and measure simulated resource use.}
\label{tab:design}
\end{table}

\paragraph{Evaluation.}
For each selected setting we report mean simulated cost per question and final-answer error on the same held-out tasks. Matching the nominal target and calibration rule does not equalise observed error. When calibration selects no setting, cost at that target is undefined. Table~\ref{tab:design} summarises the protocol.

\paragraph{Comparisons.}
Within each comparison, policies share model samples for identical prompts, answer equivalence rules and action prices. We set $w_i=1$ throughout. We compare the gate and full controller with random review, which checks each step independently with probability $1-q$. We calibrate $q$ using the same procedure. In the consultation experiment, the controller and cascades can proceed, consult or request expert review. In the two-check experiment, each policy can proceed or request a check. We select the best hand-built comparator for each simulated reviewer using calibration data only. These comparisons are descriptive.

\paragraph{Protocol revisions.}
After inspecting outputs, we corrected MuSiQue hyphen normalisation, FinQA numeric labels, reviewer notation and step wording, and the estimated effect of resampling. We reran the affected experiments on the same questions. The revised results therefore provide no independent confirmation.

\section{Results}\label{sec:results}
We first examine when to request review, then consider a lower-cost model and a second check by an imperfect reviewer.

\subsection{When should the agent ask?}\label{sec:act1}
\begin{figure}[!htbp]
\centering
\includegraphics[width=.96\linewidth]{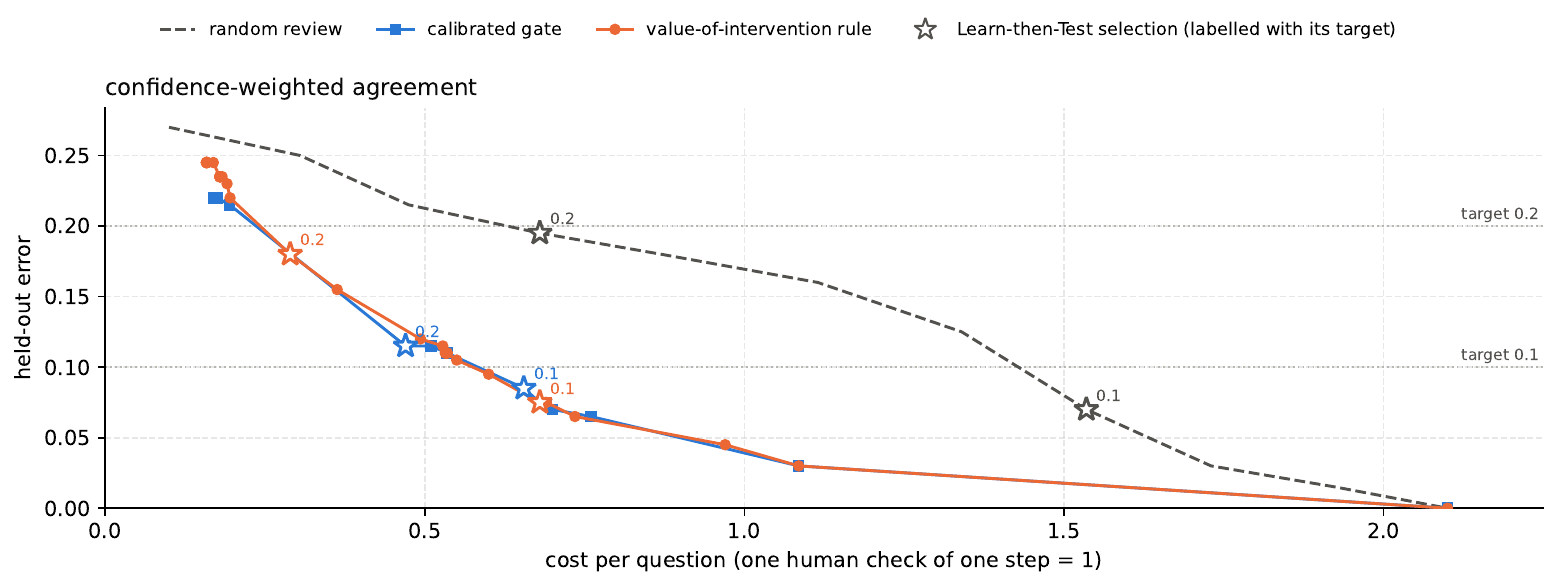}
\caption{MuSiQue cost and error across controller settings. Stars mark settings selected on separate calibration questions. Horizontal lines show nominal targets. The height of each star gives the observed test error.}
\label{fig:operating}
\end{figure}

At the nominal 10\% target, the gate on confidence-weighted agreement cost less than random review on four of five test sets (Table~\ref{tab:operating}). On MuSiQue, the gate requested 111 checks across 200 questions, compared with 287 for random review. Mean cost fell from 1.53 to 0.66 units per question, a 57\% reduction, while observed error increased from 7.0\% to 8.5\% (Figure~\ref{fig:operating}). Without review, observed error was 27.0\% on MuSiQue and 17.5--23.0\% on the two main 2Wiki splits and FinQA. The exception to the saving was the filtered 2Wiki split, where error without review was already 5.0\%. The selected random-review policy made no checks.

\begin{table}[!htbp]
\centering\small
\begin{tabular}{@{}l rr rr rr rr@{}}
\toprule
&\multicolumn{2}{c}{No review}&\multicolumn{2}{c}{Calibrated gate}&\multicolumn{2}{c}{Value-of-intervention}&\multicolumn{2}{c}{Random review}\\
\cmidrule(lr){2-3} \cmidrule(lr){4-5} \cmidrule(lr){6-7} \cmidrule(l){8-9}
Test set & Error (\%) & Cost & Error (\%) & Cost & Error (\%) & Cost & Error (\%) & Cost\\
\midrule
MuSiQue & 27.0 & 0.10 & 8.5 & 0.66 & 7.5 & 0.68 & 7.0 & 1.53 \\
2Wiki, split 1 & 18.0 & 0.10 & 5.5 & 0.24 & 6.0 & 0.33 & 5.5 & 1.51 \\
2Wiki, split 2 & 17.5 & 0.10 & 4.5 & 0.33 & 5.0 & 0.41 & 8.0 & 1.14 \\
2Wiki, filtered & 5.0 & 0.10 & 4.0 & 0.12 & 4.5 & 0.14 & 5.0 & 0.10 \\
FinQA & 23.0 & 0.11 & 8.0 & 0.45 & 8.0 & 0.45 & 9.0 & 1.58 \\
\bottomrule
\end{tabular}

\caption{Observed final-answer error and simulated cost per question at the nominal 10\% target. Each policy uses its own calibration selection. Both score-based policies use confidence-weighted agreement. Checking every step left no errors and cost 2.10 units per question on MuSiQue and 2Wiki and 2.23 on FinQA.}
\label{tab:operating}
\end{table}

With one exact reviewer, the full controller and the calibrated gate performed similarly. With confidence-weighted agreement at the 10\% target, the differences across the five test sets were at most 0.09 units in reported mean cost and one percentage point in error. Most tasks had only two steps. The controller never selected full handover. Of 779 batch expansions, 25 corrected an error and 18 introduced one.

\paragraph{Step-level discrimination and policy cost.}
Confidence-weighted agreement ranked step errors more accurately than cluster entropy on all five test sets (Table~\ref{tab:scores}). Yet similar differences in area under the receiver operating characteristic curve (AUROC) corresponded to different costs. On MuSiQue and the first 2Wiki split, the AUROC differences were 0.089 and 0.092. The entropy gate cost 3.2 and 1.25 times as much, respectively, and had lower observed error on both. On the second 2Wiki split, the entropy gate was cheaper and had higher observed error.

\begin{table}[!htbp]
\centering\small
\begin{tabular}{@{}l rr rr rr@{}}
\toprule
&\multicolumn{2}{c}{Step-level AUROC}&\multicolumn{2}{c}{Cost per question}&\multicolumn{2}{c}{Observed error (\%)}\\
\cmidrule(lr){2-3} \cmidrule(lr){4-5} \cmidrule(l){6-7}
Test set & Agreement & Entropy & Agreement & Entropy & Agreement & Entropy\\
\midrule
MuSiQue & 0.815 & 0.726 & 0.66 & 2.10 & 8.5 & 0.0 \\
2Wiki, split 1 & 0.958 & 0.866 & 0.24 & 0.30 & 5.5 & 4.0 \\
2Wiki, split 2 & 0.955 & 0.816 & 0.33 & 0.28 & 4.5 & 6.5 \\
2Wiki, filtered & 0.923 & 0.702 & 0.12 & 0.12 & 4.0 & 4.0 \\
FinQA & 0.849 & 0.826 & 0.45 & 0.62 & 8.0 & 5.0 \\
\bottomrule
\end{tabular}

\caption{Step-level AUROC on labelled steps of trajectories without intervention, and the resulting gates' costs and final errors at a nominal 10\% target. Agreement denotes confidence-weighted agreement.}
\label{tab:scores}
\end{table}

Cluster entropy is zero for every unanimous batch. On MuSiQue, checking all disagreements and accepting all unanimous answers left 20 calibration errors, exceeding the 14 allowed at the 10\% target. The deterministic entropy gate therefore checked every step, costing 2.10 units per question compared with 1.53 for random review. Reported confidence distinguishes among unanimous answers.

Threshold spacing also affected the comparison. On MuSiQue, verbalised confidence and confidence-weighted agreement both achieved AUROC 0.815, yet their gates cost 1.03 and 0.66. In a retrospective analysis with a finer grid, both cost 0.66, with observed errors of 7.5\% and 8.5\%, respectively.

\paragraph{Information from earlier steps.}
On FinQA, the final step's score predicted final failure with AUROC 0.408. The propagated risk achieved 0.840, close to the maximum step score at 0.847. The paired difference between the latter two was $-0.007$ (95\% interval $[-0.032,0.023]$). Earlier steps contributed predictive information, with no clear advantage for the product approximation over the maximum.

\subsection{Whom should the agent ask?}\label{sec:act2}
\begin{figure}[!htbp]
\centering
\includegraphics[width=\linewidth]{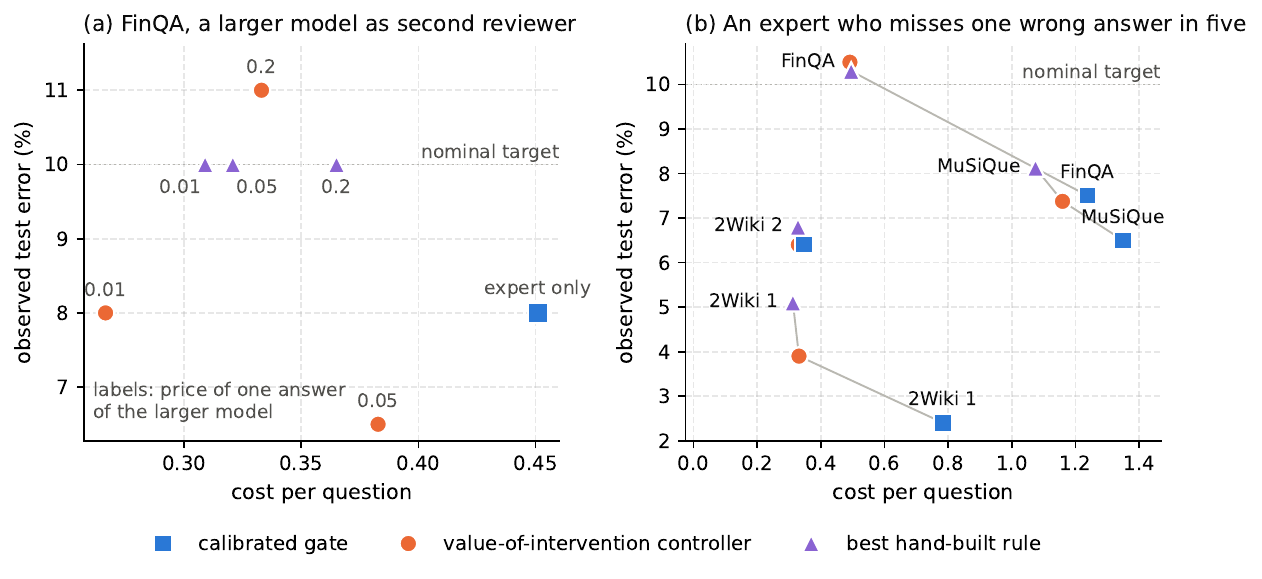}
\caption{Mean simulated cost and observed error at the nominal 10\% target. \textbf{(a)} FinQA results at three consultation prices, indicated beside each point. The expert-only gate never consults the larger model. \textbf{(b)} Results with a 20\% miss rate. Lines group policies for each split. Means use the same five simulated reviewers except on MuSiQue, where the gate passed calibration for only four. We selected the hand-built rule per reviewer on calibration data.}
\label{fig:richer}
\end{figure}

On FinQA, the controller with access to a larger model cost 15\% less than the expert-only gate at the prespecified consultation price of 0.05 units and nominal 10\% target (Figure~\ref{fig:richer}a). The controller consulted the model 87 times and requested 51 expert checks, compared with 69 checks for the gate. Mean cost was 0.38 versus 0.45 and observed error was 6.5\% versus 8.0\%. The paired cost difference was $-0.068$ units (95\% interval $[-0.135,-0.003]$ from resampling report pages with settings fixed). At a consultation price of 0.20, the controller cost 0.33 per question but its observed error reached 11.0\%.

The larger model corrected 32 of 43 consulted steps when the agent's samples disagreed. When the samples unanimously supported an incorrect answer, the larger model repeated that error in 7 of 12 cases. Neither consultation alone nor a cascade requesting expert review only on disagreement between models passed calibration at either the 5\% or the 10\% target.

The band cascade consulted the larger model above its threshold and sent steps above twice that threshold directly to the expert. At the prespecified price and 10\% target, it cost less than the controller (0.32 versus 0.38) but made more errors (20 versus 13 in 200 questions). The controller was cheaper in 59\% of 400 bootstrap resamples of the calibration questions. At the 5\% target, the controller cost 0.68 compared with 0.65 for the expert-only gate, with observed errors of 2.5\% and 4.0\%.

\subsection{When is a second check useful?}\label{sec:act3}
We evaluated five simulated reviewers on the same questions within each of four benchmark splits. Each reviewer missed an incorrect answer with probability 0.2 and preserved correct answers. Applying the gate calibrated for an exact reviewer without adjustment produced observed errors of 10.5--14.0\% on MuSiQue and 10.5--12.0\% on FinQA at the nominal 10\% target. Error remained below target on both main 2Wiki splits (6.5--7.5\% and 5.5--7.5\%).

\paragraph{Recalibration with imperfect review.}
At the 5\% target, calibration selected a one-check policy in 5 of 20 benchmark--reviewer pairs. Allowing an independent second check after acceptance increased this count to 19 of 20 for the controller and each of four simpler rules. Three rules requested another check when the initial step error estimate exceeded one, two or four times the gate threshold. The fourth applied the gate to the updated error probability. Only this fourth rule and the two-check controller used the true miss rate.

All five two-check rules produced the same error count at the first setting tested, which checked every step. Calibration failure can occur even when test error is within the target. Checking every step once yielded test error at or below 5\% in 15 of the 20 pairs, including 10 that failed calibration.

\paragraph{Cost at the 10\% target.}
Relative to the one-check gate, the two-check controller reduced mean cost by 58\% on the first 2Wiki split, 60\% on FinQA and 14\% on MuSiQue (Figure~\ref{fig:richer}b). On the second 2Wiki split costs were similar. Observed error increased from 2.4\% to 3.9\% on the first split and from 7.5\% to 10.5\% on FinQA. Two of the five simulated reviewers accounted for 92.5\% of the FinQA savings. A finer threshold grid reduced the estimated saving there to 54\% in a retrospective analysis.

The simple rule that requested a second check above twice the gate threshold came within 0.012 cost units of the controller on every split. Results also depended on independent misses. In a sensitivity analysis for the first reviewer draw, a second reviewer who repeated half of the first reviewer's misses eliminated the cost advantage on MuSiQue but preserved it on FinQA.

\section{Discussion and limitations}\label{sec:limits}
The range of available interventions helps explain the performance of the calibrated gate. When tasks are short and an exact review is inexpensive relative to full handover, the controller has few opportunities to improve on a threshold. Adding a second check or a lower-cost model changes the available trade-offs. Simple rules with access to the same interventions remained competitive. Comparisons should therefore distinguish the benefit of making an action available from that of the rule that selects it.

A score's ability to rank errors tells us little about how many steps share the same score near a decision threshold. On MuSiQue, ties among unanimous batches forced the entropy gate to check every step. The cost of using a score thus depends on the distribution of its values, the candidate thresholds and the risk target. Evaluating a policy also requires counting errors that persist after review.

\paragraph{Interpretation of calibration.}
The bound in Section~\ref{sec:ltt} assumes a fixed pipeline and independent tasks from the deployment distribution. Among 200 calibration questions, 79 on MuSiQue shared a constituent question with another and 39 on FinQA shared a report page. One FinQA question appeared in both calibration and test splits under different identifiers. Together with the protocol revisions in Section~\ref{sec:design}, these dependencies preclude interpreting the benchmark selections as deployment guarantees. In a cluster bootstrap of the calibration questions, the confidence-weighted gate cost less than random review at the 10\% target in at least 399 of 400 resamples on each unfiltered split. We assigned the cost of checking every step when calibration returned no setting. This analysis assesses sensitivity to sampling and cannot establish independence.

\paragraph{Review and scoring.}
We simulated human review and full handover. A second language model generated the consultation responses on FinQA. Returning the reference label can favour the simulated expert when labels are incorrect. Real reviewers might also introduce errors, decline a request or detect a mistake at an earlier step. Answer matching can alter comparisons \citep{northcutt2021pervasive,kamalloo2023evaluating}. For example, the scorer accepted a state when a question asked for a county. On FinQA, some prompts repeated supporting facts or exposed a requested operand.

\paragraph{Scope of the action model.}
We evaluated one primary model with a single generation seed on linear chains of two to four steps. The larger model was evaluated only on FinQA. We estimated future error and the effects of resampling on trajectories without intervention, so the estimates may be inaccurate after a correction. Assigned prices do not measure human effort or latency. A different price can change the controller's actions and requires a new evaluation.

\section*{Conclusion}
\code{ucagent} combines step-level uncertainty estimation, cost-sensitive intervention and calibration of final-answer error. On short reasoning tasks, a calibrated threshold was often competitive with more flexible policies. The results support evaluating uncertainty scores through the costs and final errors of the policies they induce. Longer workflows, human reviewers and independently sampled calibration tasks would test how well these findings generalise.

\section*{Code and data}
The project repository is \url{https://github.com/MiSpitieris/ucagent}. The datasets are distributed separately by their providers under CC BY 4.0 (MuSiQue), Apache 2.0 (the 2WikiMultiHopQA mirror used here) and MIT (FinQA). Reconstructing the reported results requires the archived run records and cached model responses, available from the authors on request. Claude (Anthropic) and OpenAI Codex assisted with implementation and manuscript preparation.

\end{document}